\documentclass[10pt,letterpaper]{article}
\usepackage[letterpaper,textwidth=6.18in,textheight=9in,centering,footskip=27pt]{geometry}
\usepackage[T1]{fontenc}
\usepackage{times}
\usepackage{amsmath,amssymb,amsthm,bm}
\usepackage{graphicx,booktabs,caption,microtype,xcolor}
\usepackage[numbers,sort&compress]{natbib}
\usepackage[dvipsnames]{xcolor}
\usepackage[colorlinks,linkcolor=NavyBlue,citecolor=NavyBlue,urlcolor=ink]{hyperref}
\hypersetup{pdftitle={Ananke-WorldModel via Contractive 4D Lorentz Dynamics},pdfauthor={Zhongping Ji}}
\graphicspath{{figures/}}
\renewcommand{\arraystretch}{1.12}

\newcommand{\R}{\mathbb R}
\newcommand{\HH}{\mathbb H}
\newcommand{\T}{\mathbb T}
\newcommand{\SO}{\mathrm{SO}}
\newcommand{\X}{\mathbf X}
\newcommand{\Y}{\mathbf Y}
\newcommand{\p}{\bm{\phi}}
\newcommand{\w}{\bm{\vartheta}}
\newcommand{\uh}{\hat u}
\newcommand{\vh}{\hat v}
\newcommand{\dist}{D_{\mathrm{Lor}}}
\newcommand{\Dbar}{\overline D}
\newcommand{\Lcal}{\mathcal L}
\newcommand{\E}{\mathbb E}
\newcommand{\Hsig}{H-SIGReg}
\newcommand{\ResHsig}{Res-H-SIGReg}
\newcommand{\scin}[2]{#1\,{\times}\,10^{#2}}
\DeclareMathOperator{\asinh}{arsinh}
\DeclareMathOperator{\clip}{clip}
\DeclareMathOperator{\spplus}{softplus}
\DeclareMathOperator{\sinc}{sinc}
\DeclareMathOperator{\sinhc}{sinhc}
\newtheorem{proposition}{Proposition}
\makeatletter
\renewcommand\paragraph{\@startsection{paragraph}{4}{\z@}{1.65ex plus .2ex minus .2ex}{-.65em}{\normalfont\normalsize\bfseries}}
\makeatother
\begin{document}
\noindent\rule{\linewidth}{1.5pt}\par
\vspace{5pt}
\begin{center}
{\fontsize{17}{20}\selectfont\bfseries
Ananke-WorldModel via Contractive 4D Lorentz Dynamics}
\end{center}
\vspace{1pt}
\noindent\rule{\linewidth}{0.55pt}
\begin{center}
{\large\bfseries Zhongping Ji}
\end{center}
\begin{abstract}
Visual planners use learned dynamics to predict the outcomes of candidate action sequences in embedding space. 
Over long rollouts, these predictions can be highly anisotropic. 
In our experiments, the covariance condition numbers of baseline models range from $10^5$ to nearly $10^7$ at step 50.
We introduce \textbf{Ananke-WorldModel} (\textbf{Ananke-WM}), 
a joint-embedding predictive world model that represents visual features as points on a product of unit hyperboloids $(\HH^3)^K$, 
each with a separate log radius.
Given recent observations and actions, a causal Transformer predicts a rotation and a Lorentz boost for each four-dimensional block. 
Both updates have closed forms, and the log radius decays exponentially.
We study how the choice of embedding affects planning in planar pushing, navigation through a doorway, and two-joint reaching.
\textbf{Exact} mixes frozen visual features with a fixed orthogonal matrix $Q$ drawn from the Haar distribution before dividing them into blocks. 
\textbf{\Hsig} learns a projection with an Epps--Pulley regularizer on the tangent coordinates. 
Our default model, \textbf{\ResHsig}, learns a residual correction to the features before applying $Q$. We initialize the correction at zero, 
penalize its magnitude, and use a weaker tangent regularizer. For periodic motion, \textbf{Hybrid} replaces half the hyperbolic blocks with circular coordinates.
With a frozen CNN and the same residual configuration across tasks, \ResHsig{} achieves 95.6\% success on PushT (72.2\% at 70\% coverage), 
48.9\% on TwoRoom, and 98.9\% on Reacher. Its mean success rate of \textbf{81.1\%} exceeds that of GeoWorld by 11.9 percentage points and that of the best baseline chosen separately for each task by 9.3 points.
At a common readout width of 96, the baseline covariance condition numbers at step 50 are $104$ to $1{,}289$ times those of \ResHsig{}.
On TwoRoom, learning the full projection with \Hsig{} raises success to 70.0\%.
With frozen DINOv2-Small features, \ResHsig{} reaches 50\% coverage in 71.1\% of PushT trials, with a mean peak coverage of 59.1\%.
\end{abstract}

\section{Introduction}
\label{sec:intro}
Joint-embedding predictive architectures (JEPAs) predict future states in embedding space instead of reconstructing pixels~\citep{assran2023ijepa,assran2025vjepa2,zhou2025dinowm}.
In visual control, a planner rolls out candidate action sequences in this space via model predictive control (MPC).
Planning in embedding space is much faster than rolling out pixel-space video models~\citep{maes2026lewm}.
Still, recent latent world models face three practical issues over long rollouts and across different control tasks.

\textbf{Collapse without frozen targets.}
When a visual encoder trains jointly without frozen weights or momentum targets, the prediction loss admits constant solutions.
Metric penalties do not prevent this on their own.
For example, the triangle-inequality term in GeoWorld~\citep{zhang2026geoworld} is zero for every exact metric, 
so it gives no anti-collapse gradient if the encoder is unfrozen.

\textbf{Spectral ill-conditioning over long rollouts.}
Frozen encoders and Gaussian regularizers such as SIGReg~\citep{balestriero2025lejepa,maes2026lewm} prevent point collapse.
Even so, Euclidean predictors and monolithic Poincar\'e-ball predictors~\citep{zhang2026geoworld} produce strongly anisotropic rollouts.
At step 50 ($N=1{,}024$ episodes, FP64 SVD), their covariance condition numbers $\kappa_2(\widehat\Sigma_{50})$ reach $1.5\times 10^5$ to $8.0\times 10^6$.
After orthogonal projection to width 96, they still range from $4.8\times 10^4$ to $2.9\times 10^6$.
In the Poincar\'e ball, the conformal factor $\lambda_x^c = 2/(1-c\|x\|^2)$ grows rapidly near the boundary~\citep{mishne2023numerical}, 
which amplifies distortion across steps.

\textbf{Topology mismatch and feature imbalance.}
Control tasks have incompatible state geometries.
Planar pushing (PushT) and doorway navigation (TwoRoom) involve branching paths that suit negative curvature.
Two-joint reaching (Reacher) lives on a compact torus $\T^2=\mathbb{S}^1\times\mathbb{S}^1$.
A single constant-curvature space rarely fits both regimes: hyperspherical embeddings reach 95.6\% on Reacher, 
but drop to 16.7\% on PushT and 31.1\% on TwoRoom.
In addition, fixed pixel-reconstruction encoders stall on TwoRoom because visual proximity disagrees with reachability through the doorway.
Finally, ordered PCA features from pretrained models such as DINOv2-Small~\citep{oquab2024dinov2} put over half their variance in the first four coordinates.
Without coordinate mixing, this imbalance distorts blockwise manifold lifts.

Our earlier contractive manifold networks, CTAN~\citep{ji2026ctan} and MAN~\citep{ji2026man}, offer a direct geometric remedy for these issues.
Both models split a feature vector into small product blocks.
Each block evolves by a closed-form tangential isometry and a finite-time logarithmic radial contraction.
The contraction pulls states toward unit toroidal or hyperbolic attractors while keeping radial gradients non-zero.
Extending this contractive predictive paradigm (\textbf{Ananke-JEPA}) from static visual backbones to temporal control, 
we introduce \textbf{Ananke-WorldModel} (\textbf{Ananke-WM}).
Ananke-WM partitions a 128-dimensional embedding into $K=32$ four-dimensional Minkowski blocks in $\R^{1,3}$, targeting $(\HH^3)^{32}$.
At each step, a causal Transformer predicts a 3D rotation and a 3D Lorentz boost per block, 
forming a closed-form 6-DOF transformation $\Lambda(\p,\w)=B(\p)\operatorname{diag}(1,R(\w))\in\SO^+(1,3)$.
A separate log radius decays exponentially outside the group step.
To avoid small-kernel launch overhead during autoregressive rollouts in PyTorch, 
we fuse the 6-DOF polar Lorentz transition and cone lift into recomputation-based CUDA kernels.

Our main contributions are as follows:

1). Product 4D Lorentz dynamics and unified residual anchoring (Section~\ref{sec:model}).
We pair 4D Minkowski cone lifting and radial contraction with closed-form 6-DOF polar Lorentz steps on $(\HH^3)^K$.
Fourth-order Taylor expansions handle zero singularities, and a factored chordal loss reduces floating-point cancellation.
Three modes share this transition core.
\textbf{Exact} anchors frozen features through a fixed Haar orthogonal matrix $Q\in O(128)$ with no regularizer.
\textbf{\Hsig} trains a full projector with Epps--Pulley regularization on the tangent coordinates, 
targeting a hyperbolic wrapped normal~\citep{nagano2019wrapped}.
Our default mode, \textbf{\ResHsig}, adds a zero-initialized residual correction before $Q$, 
penalized in norm and paired with weaker tangent regularization.
For periodic motion, \textbf{Hybrid} replaces half the blocks with circular CTAN coordinates ($\T^{32}\times(\HH^3)^{16}$).

2). Geometric and statistical analysis (Sections~\ref{sec:model} and~\ref{sec:reg}).
We show upper-sheet invariance and exponential radial decay for the bounded step, plus geodesic isometry and radial semicontraction when clipping is inactive and generators match (Proposition~1).
We contrast the bounded differential of the Lorentz logarithm with conformal blow-up in the Poincar\'e ball.
We derive the $O(B)$ batch-size scaling of the Epps--Pulley statistic, which motivates $w_{\rm reg}\propto 1/B$.
We also show that Haar orthogonal mixing $Q$ equalizes expected squared norms across blocks.

3). Cross-topology benchmark (Section~\ref{sec:exp}).
We evaluate all methods under a shared frozen CNN, a common LeWM causal Transformer, 
and official GeoWorld and LocaLeJEPA modules across PushT, TwoRoom, and Reacher (30 tasks $\times$ 3 seeds).
With one fixed configuration, \ResHsig{} averages \textbf{81.1\%} closed-loop success: 95.6\% on PushT (72.2\% at 70\% coverage), 48.9\% on TwoRoom, 
and 98.9\% on Reacher (3.8\,px tip error).
It beats every external baseline on every task, exceeding GeoWorld (69.2\%) by $+11.9$\,pp and the per-task oracle external baseline (71.8\%) by $+9.3$\,pp.
At matched width 96 and step 50, it lowers FP64 $\kappa_2$ by $104$ to $1{,}289\times$ (and up to $8{,}716\times$ with \Hsig{} on TwoRoom, where \Hsig{} reaches 70.0\% success).
On frozen DINOv2-Small features, \ResHsig{} attains 59.1\% peak coverage and 71.1\% success at 50\%, versus 50.3\% and 53.4\% for GeoWorld.

\section{Related work}
\label{sec:related}
\paragraph{Latent world models and JEPA regularization.}
Early latent world models such as PlaNet~\citep{hafner2019planet} used pixel reconstruction to keep representations informative.
JEPA world models avoid pixel decoders and predict embeddings directly.
One line of work trains predictors over frozen pretrained encoders such as DINOv2~\citep{oquab2024dinov2} and V-JEPA~2~\citep{assran2025vjepa2}, 
as in DINO-WM~\citep{zhou2025dinowm} and GeoWorld~\citep{zhang2026geoworld}.
A second line trains jointly from pixels using distributional regularizers, as in LeJEPA~\citep{balestriero2025lejepa}, LeWM~\citep{maes2026lewm}, 
and LocaLeJEPA~\citep{tandon2026localejepa}.
Res-JEPA~\citep{cai2026resjepa} takes another route, 
combining additive Euclidean residual updates with action recovery and auxiliary pose supervision from segmentation and depth models.
We stay purely self-supervised and replace additive Euclidean updates with contractive non-Euclidean group actions.
For evaluation, we adopt Res-JEPA's shared candidate-bank regret diagnostic.

\paragraph{Three recent baseline families.}
Three recent world-model families illustrate the limitations we address:
\begin{itemize}\setlength{\itemsep}{2.5pt}\setlength{\topsep}{3pt}
\item \emph{Euclidean Gaussian regularization (LeJEPA and LeWM~\citep{balestriero2025lejepa,maes2026lewm}).}
LeWM uses a flat space $\R^D$ with Sketched Isotropic Gaussian Regularization (SIGReg), 
based on the Epps--Pulley test~\citep{epps1983test}.
The approach is simple and trains end-to-end.
However, the expected test statistic has a leading term linear in batch size $B$~\eqref{eq:batch}, 
so changing $B$ without rescaling $w_{\rm reg}$ shifts the regularization weight.
Moreover, flat-space rollouts still reach high step-50 FP64 condition numbers: 
$\kappa_2(\widehat\Sigma_{50})\in[1.58\times 10^5,1.02\times 10^6]$ at $N=1{,}024$.

\item \emph{Hyperspherical uniformity (SPHERE-JEPA and LocaLeJEPA~\citep{nicollier2026sphere,tandon2026localejepa}).}
SPHERE-JEPA places embeddings on the unit sphere $\mathbb{S}^{D-1}$ with sketched spherical uniformity regularization (SUSReg).
For unit vectors in $\R^D$, a random unit projection $a^\top z$ has second moment $1/D$.
Unscaled test frequencies therefore compress projection variance as $D$ grows, 
so our controlled baseline rescales frequencies by $\sqrt{D}$.
Even after rescaling, positive spherical curvature fits periodic motion (95.6\% on Reacher) but struggles on planar pushing (16.7\%) and doorway detours (31.1\%).

\item \emph{Monolithic Poincar\'e-ball world models (GeoWorld~\citep{zhang2026geoworld}).}
GeoWorld maps frozen features into a single Poincar\'e ball $\mathbb{B}_c^D=\{x\in\R^D: c\|x\|_2^2<1\}$ via $\mathrm{expmap}_0$.
This geometry has three drawbacks.
First, the conformal factor $\lambda_x^c=2/(1-c\|x\|_2^2)$ diverges near the boundary~\citep{mishne2023numerical}, 
and rolled-out tangent features reach $\kappa_2(\widehat\Sigma_{50})\in[7.80\times 10^5,8.05\times 10^6]$ at $N=1{,}024$.
Second, its triangle-inequality penalty is identically zero for any exact metric, 
so it cannot stop collapse if the encoder is unfrozen.
Third, in continuous-action control, updates lack explicit 3D rotational group structure, 
and reference curvature checks trigger host--device synchronizations at every step.
\end{itemize}

\paragraph{Contractive manifold attractors and hyperbolic networks.}
Our transition model builds on Lorentz neural networks~\citep{chen2022fully}, hyperbolic wrapped normals~\citep{nagano2019wrapped}, 
and numerical studies of hyperbolic charts~\citep{mishne2023numerical}.
Our earlier visual backbones, CTAN~\citep{ji2026ctan} and MAN~\citep{ji2026man}, 
introduced closed-form product-manifold flows that pair tangential group isometries with finite-time radial contraction onto toroidal and hyperbolic attractors.
Here we adapt those flows from static image backbones to autoregressive, action-conditioned world models using full 6-DOF $\SO^+(1,3)$ Lorentz transitions.
We further add Haar orthogonal block equalization, unified residual-anchored tangent regularization (\ResHsig), 
and a mixed-curvature extension combining CTAN and MAN fibers.

\section{World model on product of hyperboloids}
\label{sec:model}
\begin{figure}[h!]
\centering
\includegraphics[width=1.0\linewidth]{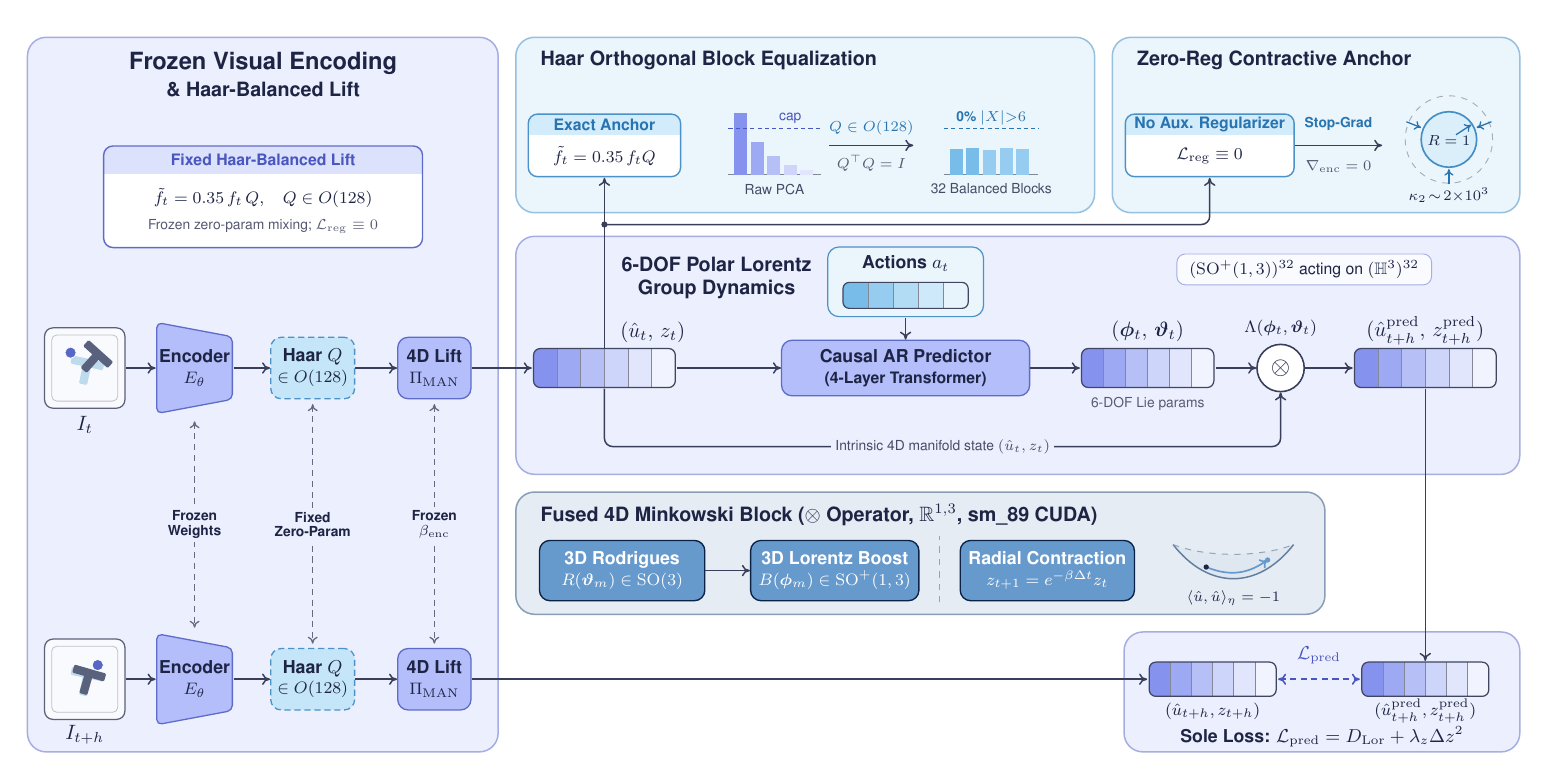}\par
{\small\textbf{(a)} Fixed embedding (Exact)}\par\medskip
\includegraphics[width=1.0\linewidth]{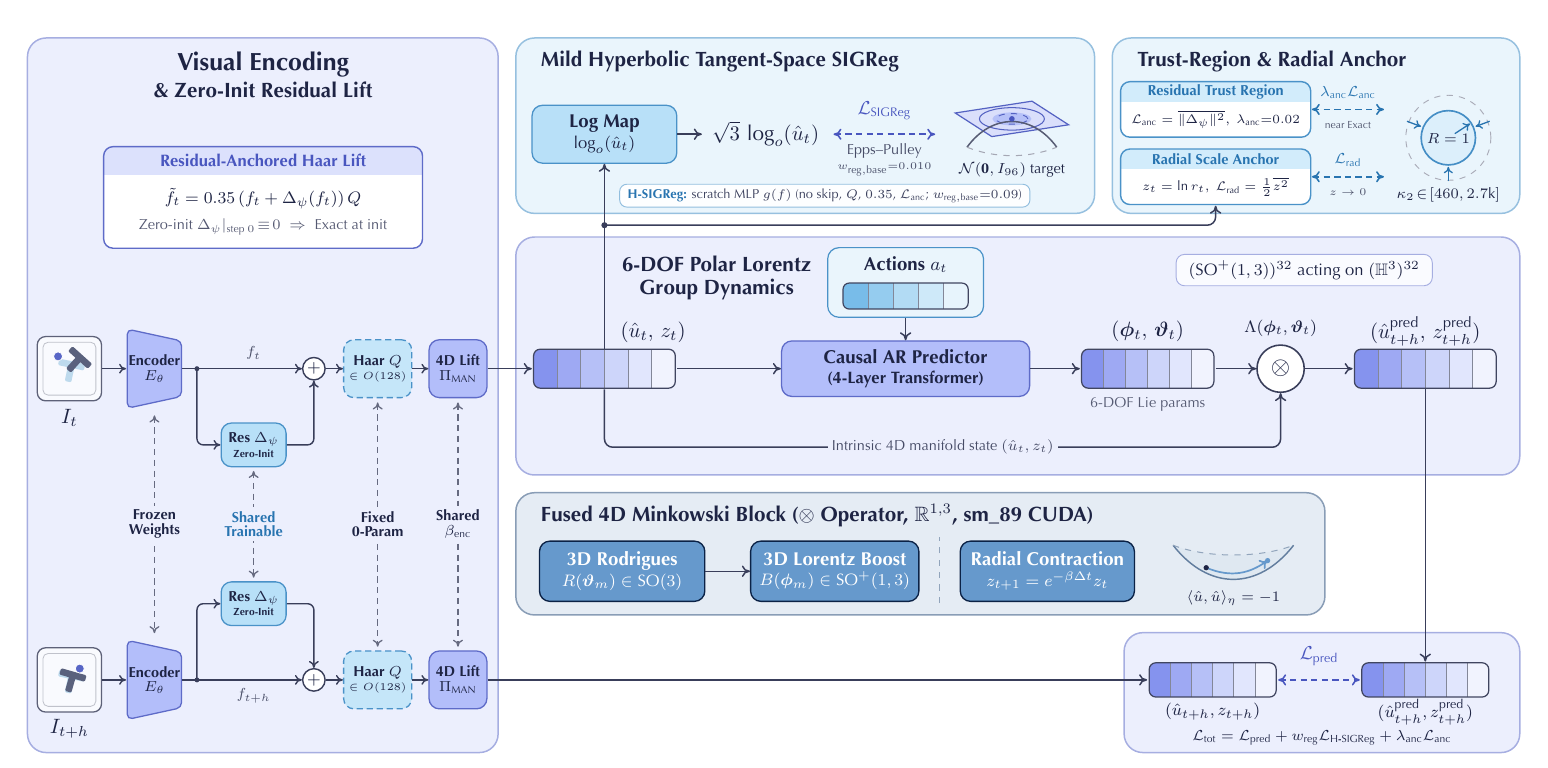}\par
{\small\textbf{(b)} Residual-anchored (\ResHsig, default; \Hsig{} replaces $0.35(f{+}\Delta_\psi)Q$ with scratch MLP $g(f)$)}\par
\caption{\textbf{Ananke-WM.} The upper path predicts the state reached by an action sequence; the lower path encodes the observed outcome. The Transformer reads the tangent coordinates and action history; log radii follow a separate recurrence outside the fused rotation-and-boost CUDA kernel. Both modes share the same Lorentz transition kernel.}
\label{fig:arch}
\end{figure}

Let $f_t=E(I_t)\in\R^{128}$ denote the features of an image $I_t$. 
We divide a transformation of $f_t$ into $K=32$ blocks of four entries. 
Each block represents a point $\uh_{m,t}$ on the unit hyperboloid $\HH^3$ and a log radius $z_{m,t}$. 
Together they define the state $s_t=((\uh_{m,t},z_{m,t}))_{m=1}^K$. Figure~\ref{fig:arch} shows the two embeddings. 
In both cases the action-conditioned predictor takes up to three successive observations and their associated actions. 
During a rollout, predicted states replace the observed states in this window.

\paragraph{Continuous-time origin (CTAN and MAN).}
Our transitions arise from a tangential--normal decomposition pairing conservative manifold motion with radial attraction. 
CTAN~\citep{ji2026ctan} uses a symplectic--gradient flow on $\R^2$, 
while MAN~\citep{ji2026man} lifts it to the future cone in $\R^{1,3}$ with $\eta=\operatorname{diag}(-1,1,1,1)$~\eqref{eq:metric} and $r_L(u)=\sqrt{-\langle u,u\rangle_\eta}>0$:
\begin{align}
 \dot x &= \underbrace{\alpha J\nabla H(x)}_{\text{symplectic tangential flow}}
          - \underbrace{\beta g(H(x))\nabla H(x)}_{\text{signed gradient dissipation}},
          & J &= \begin{pmatrix}0 & -1\\ 1 & 0\end{pmatrix}, \label{eq:ctan_ode}\\[3pt]
 \dot u &= \underbrace{\Omega u}_{\text{tangential Lorentz flow}}
          - \underbrace{\beta\log\!\big(r_L(u)/R\big)\,u}_{\text{signed normal dissipation}},
          & \Omega &\in \mathfrak{so}(1,3),\;\; \Omega^\top\eta+\eta\Omega=0, \label{eq:man_ode}
\end{align}
where $H(x)=\tfrac12(\|x\|^2-R^2)$ and $g(H)=\log(\|x\|/R)$ give the circular CTAN branch. 
Since $\langle\nabla H,J\nabla H\rangle=0$ and $\langle u,\Omega u\rangle_\eta=0$, 
tangential motion integrates to $\SO(2)$ rotations or $e^{\Delta t\,\Omega}\in\SO^+(1,3)$, 
while radial dissipation gives $\dot z=-\beta z$ for $z=\log(r/R)$. 
Setting $R=1$ and expressing $e^{\Delta t\,\Omega}$ in polar form yields~\eqref{eq:action}--\eqref{eq:step}, 
Proposition~1, and the CTAN$\times$MAN Hybrid.

\subsection{Lifting of feature vectors}
\label{sec:lift}
Write $u=(u_0,\X)$ and $v=(v_0,\mathbf v_s)$ in $\R^{1,3}$. We use the Lorentz form
\begin{equation}
 \langle u,v\rangle_\eta=-u_0v_0+\X^\top\mathbf v_s,\qquad
 \HH^3=\{u:\langle u,u\rangle_\eta=-1,\ u_0>0\}.
 \label{eq:metric}
\end{equation}
An arbitrary block $v$ of image features need not lie in the future cone. 
We first construct a positive scale $r_0$ and bound each component of its spatial numerator. Suppressing the block index, the lift is
\begin{align}
 r_0&=\sqrt{\spplus(v_0)^2+\varepsilon},&
 \bar{\mathbf v}_s&=c_{\max}\tanh(\mathbf v_s/c_{\max}),\label{eq:radius}\\
 \X&=\bar{\mathbf v}_s/r_0,&
 \uh&=\bigl(\sqrt{1+\|\X\|^2},\,\X\bigr),\label{eq:lift}\\
 z^{\rm enc}&=e^{-\beta^{\rm enc}\Delta t}\log r_0,&
 \beta^j&=\spplus(\tilde\beta^j)+\beta_{\min},\quad j\in\{\mathrm{enc},\mathrm{pred}\}.
 \label{eq:beta}
\end{align}
We set $c_{\max}=6$, $\varepsilon=10^{-4}$, $\Delta t=1$ and $\beta_{\min}=0.05$. 
Each block has its own decay parameters, initialized at $\tilde\beta^j=0.5$. 
The scale $r_0$ enters the direction through the division in~\eqref{eq:lift}. 
In particular, small values of $r_0$ can give large spatial coordinates even when every component of $\bar{\mathbf v}_s$ is small.

\begin{figure}[h!]
\centering
\includegraphics[width=.97\linewidth]{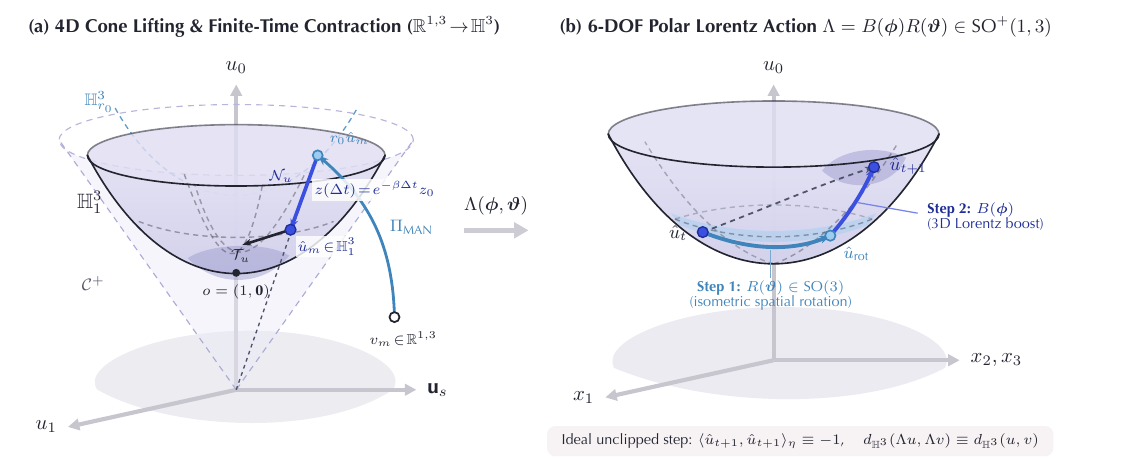}
\caption{\textbf{Geometry of one block.} Left, the lift separates a point in the future cone into its direction $\uh$ and log radius $z$. 
Right, a rotation at fixed $u_0$ followed by a boost moves the direction along the unit hyperboloid.}
\label{fig:lorentz}
\end{figure}

\subsection{Action-conditioned Lorentz dynamics}
\label{sec:action}
For each block we predict a boost $\p=b_{0.9}(\tilde{\p})$ and a rotation $\w=b_\pi(\tilde{\w})$. 
The Transformer supplies the raw vectors $\tilde{\p},\tilde{\w}\in\R^3$. We use $b_a(x)=a\tanh(\|x\|/a)x/\|x\|$ for $x\ne0$ and $b_a(0)=0$. 
Write $\phi=\|\p\|$ and $\theta=\|\w\|$. These give the polar form
\begin{equation}
 \Lambda(\p,\w)=B(\p)\operatorname{diag}(1,R(\w))\in\SO^+(1,3).
 \label{eq:action}
\end{equation}
For $\uh_t=(u_0,\X)$, the two spatial updates in Figure~\ref{fig:lorentz} follow from Rodrigues' formula and the boost.
\begin{align}
 \X_{\rm rot}&=\cos\theta\,\X+\sinc(\theta)(\w\times\X)
       +\frac{1-\cos\theta}{\theta^2}(\w^\top\X)\w,\label{eq:rot}\\
 \Y&=\X_{\rm rot}+
 \left(u_0\sinhc(\phi)+\frac{\cosh\phi-1}{\phi^2}(\p^\top\X_{\rm rot})\right)\p .
 \label{eq:boost}
\end{align}
Here $\sinc(x)=\sin(x)/x$ and $\sinhc(x)=\sinh(x)/x$. At zero their limits are one and both quadratic quotients tend to $1/2$. 
We use fourth-order Taylor expansions near zero. We initialize the output layer at zero. 
The differential of $\Y$ with respect to $\tilde{\p}$ at initialization is $u_0 I_3$, so an identity initialization admits a first-order update.

\subsection{Radial contraction and the origin logarithm}
We clip the spatial coordinates componentwise and reconstruct the positive time coordinate. 
The radial variable obeys a scalar linear equation $\dot z=-\beta^{\rm pred}z$. A step of the model is thus
\begin{equation}
 \X'=\clip(\Y,-20,20),\qquad
 \uh'=(\sqrt{1+\|\X'\|^2},\X'),\qquad
 z'=e^{-\beta^{\rm pred}\Delta t}z.
 \label{eq:step}
\end{equation}
The ambient vector is $\exp(\clip(z',-4,4))\,\uh'$. The loss uses $z'$ directly. 
Even with spatial clipping, $\langle\uh',\uh'\rangle_\eta=-1$ in exact arithmetic and $|z_T|\le e^{-T\beta_{\min}\Delta t}|z_0|$ after $T$ steps.

\begin{proposition}
For states $s=((\uh_m,z_m))_m$ and $\bar s=((\bar u_m,\bar z_m))_m$, define the squared product distance
\[
 d_*^2(s,\bar s)=\sum_m\big[d_{\HH^3}^2(\uh_m,\bar u_m)+(z_m-\bar z_m)^2\big].
\]
If both states undergo the same rotations, boosts and decay rates, with exact coefficients and no clipping, their images under one step $F$ satisfy
\begin{equation}
 d_*^2(Fs,F\bar s)=d_*^2(s,\bar s)
 -\sum_m(1-e^{-2\beta_m^{\rm pred}\Delta t})(z_m-\bar z_m)^2 .
 \label{eq:semi}
\end{equation}
\end{proposition}
\begin{proof}
The rotation is orthogonal. The boost fixes the perpendicular plane and acts on time and the parallel coordinate by a matrix with diagonal $\cosh\phi$ and off-diagonal $\sinh\phi$. 
Both maps preserve $\langle\cdot,\cdot\rangle_\eta$ and hence $d_{\HH^3}(\uh,\vh)=\operatorname{arcosh}(-\langle\uh,\vh\rangle_\eta)$. Substitution of $z'$ from~\eqref{eq:step} gives~\eqref{eq:semi}.
\end{proof}

The radial coordinates contract. Distinct histories can produce different boosts and rotations, and clipping can change the directional distance.

\begin{figure}[h!]
\centering
\includegraphics[width=.9\linewidth]{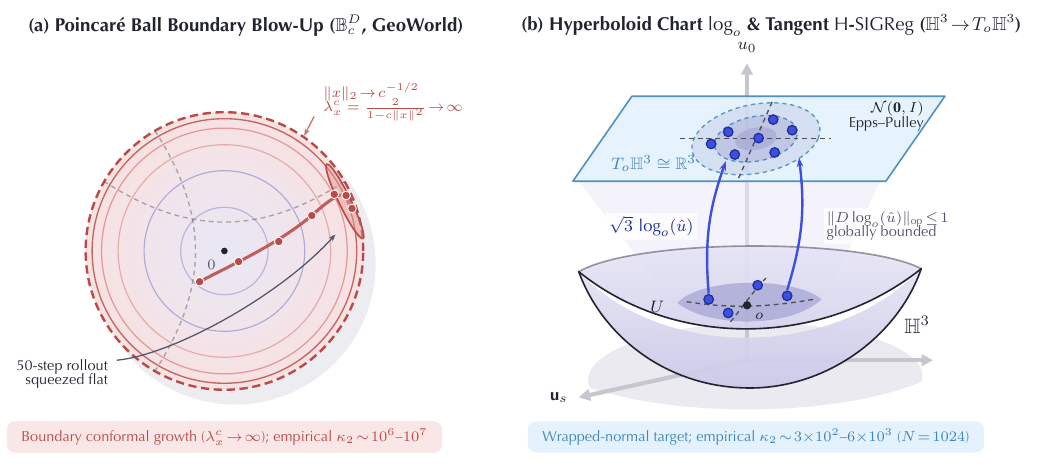}
\caption{\textbf{Hyperbolic coordinates.} The Poincar\'e metric stretches displacements near the boundary. 
The logarithm maps all points to a common tangent space. Section~\ref{sec:spectrum} reports the condition numbers.}
\label{fig:charts}
\end{figure}

\paragraph{Tangent coordinates.}
The network reads a point through its logarithm at $o=(1,\mathbf0)$. For $r=\|\X\|$ we compute
\begin{equation}
 \log_o\uh=\psi(r)\X,\qquad
 \psi(r)=
 \begin{cases}
 \asinh(r)/r & r^2>\tau,\\
 1-r^2/6+3r^4/40 & r^2\leq\tau .
 \end{cases}
 \label{eq:log}
\end{equation}
The threshold $\tau$ is $10^{-5}$ in the fused kernel and $10^{-6}$ in the probes. 
At radius $\rho=\asinh r$, the hyperbolic and tangent metrics are $d\rho^2+\sinh^2\rho\,d\Omega^2$ and $d\rho^2+\rho^2 d\Omega^2$. 
The singular values of the exact logarithm are therefore $1,\rho/\sinh\rho,\rho/\sinh\rho$. 
At the same radius in the Poincar\'e ball, $\|x\|=\tanh(\rho/2)$, 
so the conformal factor $2/(1-\|x\|^2)=1+\cosh\rho$ grows exponentially (Figure~\ref{fig:charts})~\citep{mishne2023numerical}.

\subsection{Fixed, learned, and residual-anchored embeddings}
\label{sec:reg}
\begingroup
\setlength{\intextsep}{4.5pt plus 1pt minus 1pt}
\setlength{\abovedisplayskip}{4.5pt plus 1pt minus 1pt}
\setlength{\belowdisplayskip}{4.5pt plus 1pt minus 1pt}
\setlength{\parskip}{1pt}
A linear layer maps the concatenated tangent vectors $y_m=\sqrt{3}\log_o\uh_m$ to the Transformer input. 
We consider three embeddings of the visual features on the same Lorentz core.

\paragraph{Fixed embedding (Exact).}
We transform the row vector $f$ to $\tilde f=\alpha_0 f Q$, with $\alpha_0=0.35$, and freeze the encoder and its radial parameters. 
We draw $Q$ once from the Haar distribution on $O(128)$ by a sign-corrected Gaussian QR decomposition~\citep{mezzadri2007haar}. 
This mixes coordinates before we divide them into consecutive groups of four. For a feature of dimension $D=4K$, 
the expected energy in any block $m$ is
\begin{equation}
 \E_Q\!\left[\|\tilde f_m\|^2\mid f\right]
 =\alpha_0^2\sum_{j\in m} f\,\E[q_jq_j^\top]\, f^\top
 =\frac{\alpha_0^2}{K}\|f\|^2 ,
 \label{eq:haar}
\end{equation}
since each column $q_j$ of $Q$ is uniform on the unit sphere. 
The same identity applied to centered features gives the expected share of the total variance. 
This property is useful when the encoder orders features by principal component (Figure~\ref{fig:product}).

\begin{figure}[h!]
\centering
\includegraphics[width=.95\linewidth]{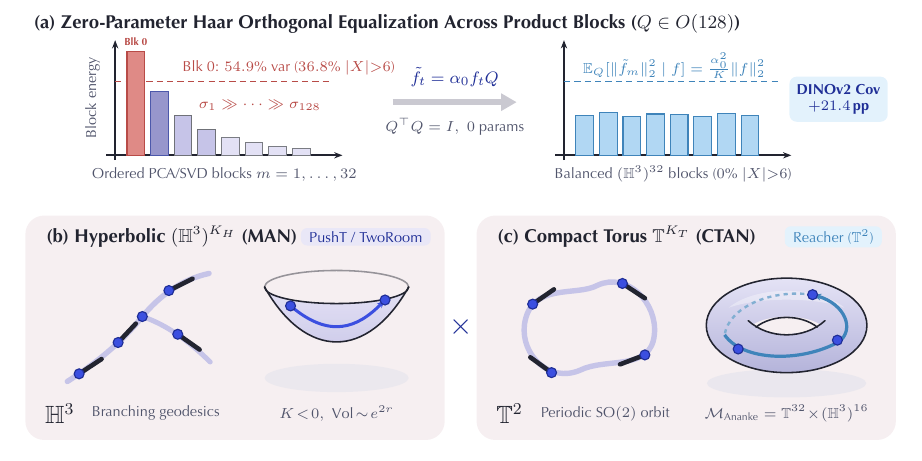}
\vspace{-4pt}
\caption{\textbf{Distributing features across blocks.} (a) Orthogonal mixing spreads DINOv2 principal components across blocks (PushT percentages). (b,c) Hybrid combines hyperbolic motion with planar unit-vector rotations.}
\label{fig:product}
\end{figure}
\vspace{-6pt}

\vspace{-4pt}
\paragraph{Learned embedding (\Hsig).}
We replace $\alpha_0 fQ$ by a two-layer perceptron $g(f)$ and train it with the predictor. 
We regularize the scaled tangent coordinates towards a standard Gaussian by matching one-dimensional characteristic functions~\citep{epps1983test,balestriero2025lejepa}. 
This gives a wrapped normal target on each hyperboloid~\citep{nagano2019wrapped}. With $L$ frames in a clip and $B$ clips per batch, we use
\begin{equation}
 \Lcal_{\rm reg}=\frac{1}{L}\sum_{\tau=1}^L
 \mathrm{SIGReg}_B(\{y_{i\tau}\}_{i=1}^B)
 +\frac{1}{2BLK}\sum_{i,\tau,m}z_{i\tau m}^2 .
 \label{eq:reg}
\end{equation}
Here $y$ concatenates the $K$ blocks. For each of 512 random unit directions $a$, 
let $\hat\varphi(t)=B^{-1}\sum_i\exp(\mathrm{i}t a^\top y_i)$. 
We average $B\int_\R|\hat\varphi(t)-e^{-t^2/2}|^2 e^{-t^2/2}\,dt$ over directions, 
using symmetry and 17 trapezoidal nodes on $[0,3]$. For independent samples with characteristic function $\varphi$, 
the expected squared error at frequency $t$ is
\begin{equation}
 \E|\hat\varphi(t)-e^{-t^2/2}|^2=
 |\varphi(t)-e^{-t^2/2}|^2+\frac{1-|\varphi(t)|^2}{B}.
 \label{eq:batch}
\end{equation}
The first term contributes linearly in $B$ to the statistic. We therefore set $w_{\rm reg}=0.09(128/B)$ in the training objective. 
The fixed embedding uses $w_{\rm reg}=0$.

\vspace{-4pt}
\paragraph{Unified residual-anchored embedding (\ResHsig).}
Unconstrained \Hsig{} reshapes wall-dominated TwoRoom features effectively, 
yet its scratch projector and strong 96D isotropic push can over-regularize clean or low-DOF tasks. 
For a single fixed configuration across topologies, we place a zero-initialized two-layer residual adapter $\Delta_\psi$ (LayerNorm--Linear--GELU--Linear, zero output weights) before $Q$:
\begin{equation}
 \tilde f = \alpha_0\bigl(f + \Delta_\psi(f)\bigr)Q, \qquad
 \Lcal_{\rm anc} = \frac{1}{BLD}\sum_{i,\tau}\|\Delta_\psi(f_{i\tau})\|_2^2 .
 \label{eq:res_hsig}
\end{equation}
At step 0, $\Delta_\psi\equiv 0$ matches Exact identically; 
during training we add $w_{\rm reg}=0.010(128/B)$ and $\lambda_{\rm anc}\Lcal_{\rm anc}$ ($\lambda_{\rm anc}=0.02$) to~\eqref{eq:objective}, 
keeping clean geometric cues intact while allowing controlled warping.

\vspace{-4pt}
\subsection{Prediction loss and planning}
For two points $\uh=(u_0,\X)$ and $\vh=(v_0,\mathbf V)$ on the unit hyperboloid we use the squared chordal dissimilarity
\begin{align}
 \dist(\uh,\vh)
 &=2(-\langle\uh,\vh\rangle_\eta-1)
   =4\sinh^2\!\left(\tfrac12 d_{\HH^3}(\uh,\vh)\right)\nonumber\\
 &=\|\X-\mathbf V\|^2-
 \left(\frac{(\X-\mathbf V)^\top(\X+\mathbf V)}{u_0+v_0}\right)^2 .
 \label{eq:chord}
\end{align}
The last expression follows by factoring $u_0^2-v_0^2$. It avoids subtracting nearly equal time coordinates. 
We set negative values due to roundoff to zero. Let $\Dbar$ be the mean of~\eqref{eq:chord} over the $K$ blocks. 
The loss for predicting state $s$ by $s'$ is
\begin{equation}
 \ell(s',s)=\Dbar(s',s)+\frac{\lambda_z}{K}\|z'-z\|^2,\qquad \lambda_z=0.25 .
 \label{eq:loss}
\end{equation}
We train on clips of seven frames. The first three observations provide context. 
We average the one-step losses at these three positions to obtain $\Lcal_{\rm TF}$. 
Starting from the last context frame $t$, we also predict $H=4$ steps with the recorded actions, 
feeding each prediction back into the model. We minimize
\begin{equation}
 \Lcal=\tfrac12\Lcal_{\rm TF}+\frac{1}{2H}\sum_{h=1}^H
      \ell(s'_{t+h},s_{t+h})+w_{\rm reg}\Lcal_{\rm reg}+\lambda_{\rm anc}\Lcal_{\rm anc},
 \label{eq:objective}
\end{equation}
with $\lambda_{\rm anc}=0$ for Exact and \Hsig{} and $\lambda_{\rm anc}=0.02$ for \ResHsig. 
The first rollout step also supplies the final one-step prediction; when the projection is learned, 
gradients pass through both predicted and target embeddings.

\vspace{-4pt}
\paragraph{Visual planning.}
We encode a goal image once to obtain $g$. Given the recent history, we choose actions by minimizing
\begin{equation}
 J(a_{t:t+P-1})=\sum_{h=1}^P w_h\,c(s'_{t+h},g),\qquad
 c(s,g)=\sqrt{\max\{\Dbar(s,g)/3,10^{-12}\}} .
 \label{eq:plan}
\end{equation}
We give the last three steps unit weight and the preceding steps weight $0.15$. For closed-loop control, 
the cross-entropy method (CEM) samples 256 sequences and refits the sampling distribution to the best 24 in each of five iterations. 
We execute two actions, observe the new state and replan. Only the directions enter the goal cost.

\vspace{-4pt}
\paragraph{Periodic coordinates.}
For two-joint reaching we also use a hybrid state in $\T^{32}\times(\HH^3)^{16}$. A fixed orthogonal matrix obtained by QR mixes the features. 
We group the first 64 entries in pairs and normalize each pair to a unit vector $q_k$. 
We scale the remaining entries by 0.35 and lift them to 16 hyperbolic blocks. 
The predictor advances each $q_k$ by a planar rotation of angle $\pi\tanh\omega_k$ and each hyperbolic block by~\eqref{eq:rot}--\eqref{eq:step}. 
Each factor carries a decaying log radius. We average the losses over the two groups with equal weights. 
The planning cost is $\sqrt{\max\{(\Dbar_{\T}+\Dbar_{\HH})/2,10^{-12}\}}$, 
where $\Dbar_{\T}$ averages $\|q_k-q'_k\|^2$ over circles and $\Dbar_{\HH}$ averages~\eqref{eq:chord}.

\vspace{-8pt}
\section{Experiments}
\label{sec:exp}
\vspace{-4pt}
We compare transition models under a common visual encoder, Transformer backbone and planner. 
Across all three environments, we train a convolutional encoder by universal saturation-weighted image reconstruction for 2,600 steps (weighting foreground pixels and chromatic saturation equally across tasks), 
then freeze it, so Tables~\ref{tab:planning}--\ref{tab:abl} share the exact same visual pretraining rule. 
The predictor uses the four-layer, four-head Transformer of LeWorldModel~\citep{maes2026lewm} with width 128. 
We train for 3,000 AdamW steps with BF16 mixed precision, batch size 256, peak learning rate $1.5\times10^{-3}$, 
120 warmup steps and cosine decay. Each environment provides 1,200 training episodes with $64\times64$ RGB observations.
We train each model with three random seeds (42, 43, and 44) and report the mean across seeds.

The Euclidean baseline is LeWM, and the GeoWorld baseline uses the Poincar\'e operations and triangle term of~\citet{zhang2026geoworld}. 
GeoWorld + SIGReg adds a learned projector and Gaussian regularization. 
For SPHERE-JEPA we use the spherical loss from LocaLeJEPA~\citep{tandon2026localejepa} and scale the test frequencies by $\sqrt{D}$, 
since a random unit projection of a unit vector has second moment $1/D$.
\endgroup

\subsection{Planning from images}
\label{sec:planning}
\begingroup
\setlength{\intextsep}{5pt plus 1pt minus 1pt}
\setlength{\parskip}{1pt}
\begin{table}[h!]
\caption{\textbf{Closed-loop success (\%) under the unified frozen CNN encoder (30 tasks $\times$ 3 seeds).} Track~1: frozen-anchor; Track~2: learned projector + regularizer (\ResHsig{} uses one fixed config across all three tasks); bottom: per-task best mode per family (oracle). Mean averages PushT~50\%, TwoRoom, and Reacher.}
\label{tab:planning}
\centering\small
\renewcommand{\arraystretch}{1.0}
\begin{tabular*}{\linewidth}{@{\extracolsep{\fill}}lccccc@{}}
\toprule
Model & PushT (50\%) & PushT (70\%) & TwoRoom & Reacher & Mean\\
\midrule
\multicolumn{6}{@{}l}{\textit{Track 1: Frozen-anchor geometry (zero projector, no distributional regularizer)}}\\
GeoWorld & $86.6\pm4.7$ & $54.4\pm1.6$ & $\mathbf{33.3\pm0.0}$ & $87.8\pm1.6$ & 69.2\\
\textbf{Ananke-WM (Exact)} & $\mathbf{93.3\pm2.7}$ & $\mathbf{66.7\pm4.7}$ & $31.1\pm3.1$ & $85.6\pm1.6$ & \textbf{70.0}\\
\textbf{Ananke-WM (Hybrid)} & --- & --- & --- & $\mathbf{88.9\pm1.6}$ & ---\\
\midrule
\multicolumn{6}{@{}l}{\textit{Track 2: Learned projector + batch-calibrated distributional regularizer}}\\
LeWM & $57.8\pm7.8$ & $25.6\pm1.6$ & $32.2\pm4.2$ & $85.6\pm4.2$ & 58.5\\
SPHERE-JEPA & $16.7\pm2.7$ & $5.6\pm1.6$ & $31.1\pm4.2$ & $95.6\pm1.6$ & 47.8\\
GeoWorld + SIGReg & $44.4\pm1.6$ & $25.6\pm1.6$ & $27.8\pm6.9$ & $84.5\pm3.2$ & 52.2\\
\textbf{Ananke-WM (\Hsig)} & $55.6\pm6.8$ & $34.4\pm8.3$ & $\mathbf{70.0\pm5.5}$ & $56.7\pm7.2$ & 60.8\\
\textbf{Ananke-WM (\ResHsig)} & $\mathbf{95.6\pm4.2}$ & $\mathbf{72.2\pm3.2}$ & $48.9\pm1.6$ & $\mathbf{98.9\pm1.6}$ & \textbf{81.1}\\
\midrule
\multicolumn{6}{@{}l}{\textit{Per-task best mode within each family (oracle mode selection)}}\\
GeoWorld family (Track 1 / 2) & $86.6$ & $54.4$ & $33.3$ & $87.8$ & 69.2\\
\textbf{Ananke-WM (\ResHsig{} / \Hsig)} & $\mathbf{95.6}$ & $\mathbf{72.2}$ & $\mathbf{70.0}$ & $\mathbf{98.9}$ & \textbf{88.2}\\
\bottomrule
\end{tabular*}
\end{table}

\paragraph{Unified single-configuration sweep.}
Without changing a single hyperparameter across tasks, \textbf{\ResHsig} averages \textbf{81.1\%} closed-loop success, 
outperforming every baseline on every individual environment: $+11.9$\,pp over GeoWorld (69.2\%), 
$+22.6$\,pp over LeWM (58.5\%), $+28.9$\,pp over GeoWorld + SIGReg (52.2\%), $+33.3$\,pp over SPHERE-JEPA (47.8\%), 
and $+9.3$\,pp above even the per-task oracle best external baseline (71.8\%).

\paragraph{PushT and TwoRoom.}
On PushT~\citep{chi2025diffusion} (32 steps, horizon 14), \ResHsig{} solves 95.6\% of trials at 50\% coverage (72.2\% at 70\%, $+17.8$\,pp over GeoWorld; 76.7\% best coverage, 
$4.3^\circ$ terminal angle error), while frozen-anchor Exact reaches 93.3\% / 66.7\% ($3.4^\circ$). On TwoRoom~\citep{sobal2025pldm} (40\,px threshold, horizon 16, 34 steps), 
both GeoWorld modes stall at 33.3\% and 27.8\%; \ResHsig{} lifts success to 48.9\% ($+15.6$\,pp over GeoWorld), and unconstrained \Hsig{} reaches 70.0\% (71.1\% doorway crossing; $+36.7$\,pp over GeoWorld). 
On the 48-candidate bank (Figure~\ref{fig:room}, 30 tasks, seed 42~\citep{cai2026resjepa}), \Hsig{} attains the lowest regret (38.3\,px vs.\ 48.9 GeoWorld, 53.7 SPHERE-JEPA, 60.3 LeWM).

\begin{figure}[h!]
\centering
\includegraphics[width=.9\linewidth]{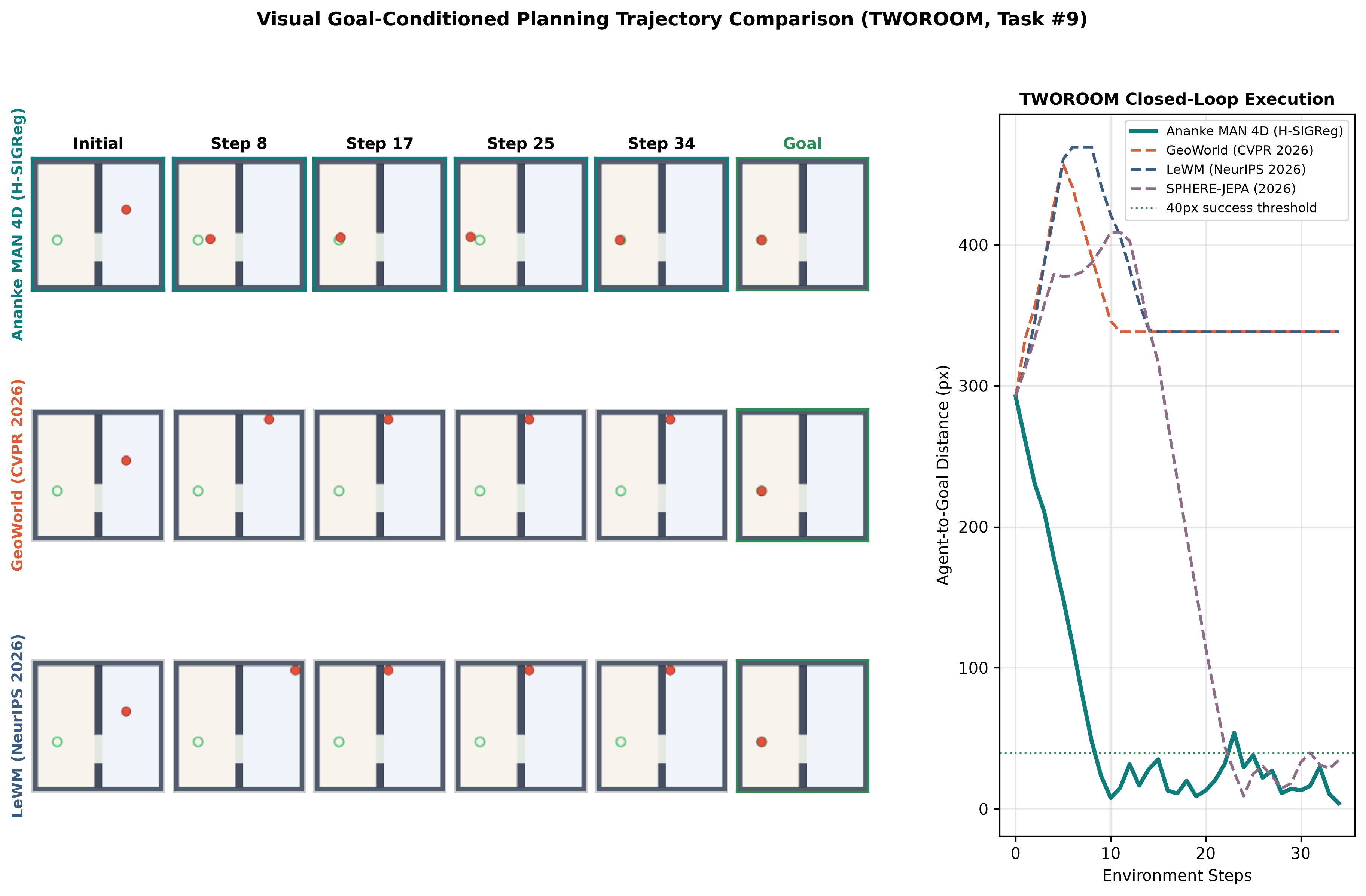}
\caption{\textbf{TwoRoom.} Ananke-WM (\Hsig, top) turns down and crosses by step eight. GeoWorld and LeWM approach the wall. We selected this run from 20 pairs by the margin over the best baseline (seed 42).}
\label{fig:room}
\end{figure}

\paragraph{Reacher and family summary.}
On Reacher~\citep{tassa2018dmc} (28 steps, 25\,px goal, horizon 14), \ResHsig{} solves \textbf{98.9\%} of trials (89/90 across 3 seeds, 
\textbf{3.8\,px} best tip error, $5.7^\circ$ joint error, $R^2=0.639$), 
beating GeoWorld (87.8\%) by $+11.1$\,pp and SPHERE-JEPA (95.6\%) by $+3.3$\,pp; 
on Track~1, Hybrid raises Exact from 85.6\% to 88.9\% ($14.4\to12.2$\,px). 
Pairing pure-hyperbolic \ResHsig{} with \Hsig{} reaches 88.2\% oracle family mean vs.\ 69.2\% for GeoWorld ($+19.0$\,pp).
\endgroup

\subsection{Conditioning of open-loop predictions}
\label{sec:spectrum}
\begingroup
\setlength{\intextsep}{4.5pt plus 1pt minus 1pt}
\setlength{\abovedisplayskip}{4.5pt plus 1pt minus 1pt}
\setlength{\belowdisplayskip}{4.5pt plus 1pt minus 1pt}
\setlength{\parskip}{1pt}
We predict 50 steps for $N=1{,}024$ held-out episodes using recorded actions. At each step the singular values $s_1\geq\cdots\geq s_d$ of the centered readouts $Z\in\R^{N\times d}$ give the FP64 estimate
\begin{equation}
 \kappa_2(\widehat\Sigma)=\frac{\lambda_{\max}(\widehat\Sigma)}{\lambda_{\min}(\widehat\Sigma)}
 =\left(\frac{s_1}{s_d}\right)^2,\qquad \widehat\Sigma=\frac{Z^\top Z}{N-1}.
 \label{eq:kappa}
\end{equation}
We use tangent vectors for hyperboloids, unit vectors for circles and raw outputs for LeWM and SPHERE-JEPA. For $d>96$, 
we also report the median over five independent Haar projections to 96 dimensions.

\begin{figure}[h!]
\centering
\includegraphics[width=1.0\linewidth]{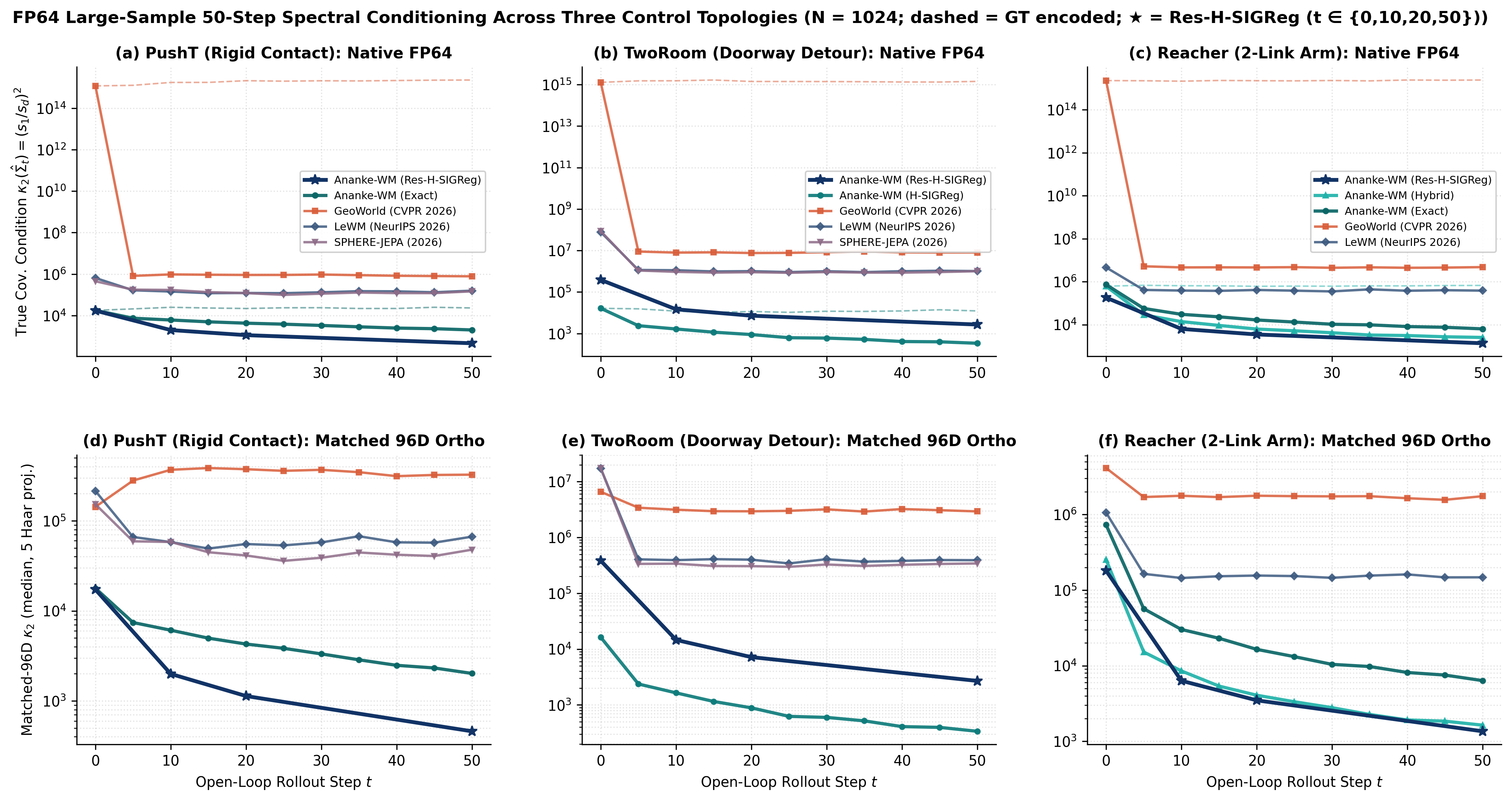}
\caption{\textbf{50-step open-loop conditioning (FP64, seed 42).} Top, native width. 
Bottom, width 96. Dashed curves show encoded observations; dark-blue stars plot unified \ResHsig{} at $t\in\{0,10,20,50\}$.}
\label{fig:cond_3env}
\end{figure}

\begin{table}[h!]
\caption{\textbf{Covariance $\kappa_2$ at step 50 ($N=1{,}024$, FP64, seed 42).} All predicted readouts attain full numerical rank under our SVD tolerance. 
All three environments use the same saturation-weighted CNN as Table~\ref{tab:planning}.}
\label{tab:spectrum}
\centering\small
\renewcommand{\arraystretch}{1.0}
\begin{tabular*}{\linewidth}{@{\extracolsep{\fill}}lcrrrrrr@{}}
\toprule
 & & \multicolumn{2}{c}{PushT} & \multicolumn{2}{c}{TwoRoom} & \multicolumn{2}{c}{Reacher}\\
\cmidrule(lr){3-4}\cmidrule(lr){5-6}\cmidrule(l){7-8}
Model & $d$ & Native & 96 & Native & 96 & Native & 96\\
\midrule
LeWM &128& $\scin{1.58}{5}$ & $\scin{6.66}{4}$ & $\scin{1.02}{6}$ & $\scin{3.92}{5}$ & $\scin{3.82}{5}$ & $\scin{1.48}{5}$\\
SPHERE-JEPA &128& $\scin{1.47}{5}$ & $\scin{4.78}{4}$ & $\scin{1.01}{6}$ & $\scin{3.42}{5}$ & --- & ---\\
GeoWorld &128& $\scin{7.80}{5}$ & $\scin{3.25}{5}$ & $\scin{8.05}{6}$ & $\scin{2.93}{6}$ & $\scin{4.76}{6}$ & $\scin{1.75}{6}$\\
\midrule
Exact &96& $\scin{2.02}{3}$ & $\scin{2.02}{3}$ & --- & --- & $\scin{6.34}{3}$ & $\scin{6.34}{3}$\\
\Hsig &96& --- & --- & $\mathbf{\scin{3.37}{2}}$ & $\mathbf{\scin{3.37}{2}}$ & --- & ---\\
Hybrid &112& --- & --- & --- & --- & $\scin{2.53}{3}$ & $\scin{1.63}{3}$\\
\textbf{\ResHsig} &96& $\mathbf{\scin{4.60}{2}}$ & $\mathbf{\scin{4.60}{2}}$ & $\scin{2.69}{3}$ & $\scin{2.69}{3}$ & $\mathbf{\scin{1.36}{3}}$ & $\mathbf{\scin{1.36}{3}}$\\
\bottomrule
\end{tabular*}
\end{table}

Native $\kappa_2$ is lower at step 50 than at step 0 for every model in Figure~\ref{fig:cond_3env}, 
where layer normalization puts GeoWorld's encoded observations near a hyperplane. 
At matched width 96 (Table~\ref{tab:spectrum}), the single fixed \ResHsig{} configuration lowers $\kappa_2$ by $104\text{--}707\times$ on PushT ($4.60\times 10^2$; 
3-seed median $4.60\times 10^2$), $127\text{--}1{,}090\times$ on TwoRoom ($2.69\times 10^3$; 
median $2.44\times 10^3$), and $109\text{--}1{,}289\times$ on Reacher ($1.36\times 10^3$; 
median $1.36\times 10^3$). Across all Ananke-WM modes, 
matched-96 ratios reach $24\text{--}161\times$ for Exact on PushT ($19.7\times$ at $N=256$), $1{,}017\text{--}8{,}716\times$ for \Hsig{} on TwoRoom, 
and $90\text{--}1{,}070\times$ for Hybrid on Reacher.

On PushT, covariance effective rank $\exp(-\sum_i p_i\log p_i)$, $p_i=s_i^2/\sum_j s_j^2$, 
rises from 12.2 (Exact) to 25.6 (\ResHsig), exceeding SPHERE-JEPA (24.2) while maintaining top planning. 
In TwoRoom, GeoWorld has lower relative error than \Hsig{} (0.208 vs.\ 0.443) yet higher regret. 
We normalize step-50 error by mean target distance under a cyclic shift within groups of 256 episodes.
\endgroup

\subsection{Which parts of the model matter for pushing?}
\label{sec:abl}
\begingroup
\setlength{\intextsep}{3.5pt plus 1pt minus 1pt}
\setlength{\parskip}{0.5pt}
\linespread{1.025}\selectfont
We compare the product with a single $\HH^{127}$ using a boost alone, input scale $0.35/\sqrt{32}$, 
no orthogonal mixing and a smooth bound on the spatial norm. 
At step 50 the single block gives $\kappa_2=2.49\times10^6$ at width 127 and $8.04\times10^4$ at width 96 (seed 42), 
or 39.8 times the value for Exact at equal width.

\begin{table}[h!]
\caption{\textbf{PushT with two frozen encoders.} Percentages are means over 30 tasks and three seeds. 
We report standard deviations for best coverage. The CNN matches Tables~\ref{tab:planning} and~\ref{tab:spectrum} directly.}
\label{tab:abl}
\centering\small
\renewcommand{\arraystretch}{0.94}
\begin{tabular*}{\linewidth}{@{\extracolsep{\fill}}llccc@{}}
\toprule
Encoder & Model & Best coverage & Success at 50\% & Success at 70\%\\
\midrule
CNN & \textbf{\ResHsig} & $\mathbf{76.7\pm2.0}$ & $\mathbf{95.6}$ & $\mathbf{72.2}$\\
 & Exact & $76.2\pm1.7$ & 93.3 & 66.7\\
 & \quad without radial loss & $76.2\pm1.7$ & 93.3 & 66.7\\
 & \quad without rotation & $74.6\pm1.2$ & 94.4 & 63.3\\
 & \quad with unit radius & $75.1\pm0.6$ & $\mathbf{95.6}$ & 70.0\\
 & Single $\HH^{127}$ & $74.2\pm1.4$ & 92.2 & 63.3\\
\midrule
DINOv2-S & LeWM & $47.0\pm3.8$ & 50.0 & 22.2\\
 & GeoWorld & $50.3\pm2.4$ & 53.4 & 23.3\\
 & Exact, $Q=I$ & $30.8\pm3.2$ & 26.6 & 3.3\\
 & Exact, Haar $Q$ & $52.2\pm1.6$ & 53.4 & 26.7\\
 & \Hsig & $56.6\pm3.1$ & 58.9 & $\mathbf{38.9}$\\
 & \textbf{\ResHsig} & $\mathbf{59.1\pm2.3}$ & $\mathbf{71.1}$ & 36.6\\
\bottomrule
\end{tabular*}
\end{table}

\vspace{-4pt}
\paragraph{Changing the transition.}
The frozen-anchor CNN variants in Table~\ref{tab:abl} differ by at most two points in mean best coverage. 
Compared with the single $\HH^{127}$ block, Exact gains 2.0 points in coverage and 3.4 points at 70\% while reducing matched-width $\kappa_2$ by $39.8\times$ (3-seed median $1.98\times 10^3$ vs.\ $2.02\times 10^6$ native and $8.08\times 10^4$ matched 96D), 
and \ResHsig{} further lifts coverage to 76.7\% and 70\% success to 72.2\% at $\kappa_2=4.60\times 10^2$. 
Setting $\lambda_z=0$ and freezing radial decay reproduces Exact identically across all three seeds because the frozen radial coordinate is decoupled from directional prediction. 
The unit-radius variant projects onto 96 orthogonal coordinates, bounds each triple with $b_{2.5}$, and applies $\exp_o$, reaching 70.0\% at the 70\% threshold with lower effective rank.

\vspace{-4pt}
\paragraph{Changing the embedding and residual anchor sweep.}
We pool DINOv2-Small~\citep{oquab2024dinov2} patch tokens on a $4\times4$ grid with the class token ($224\times224$ input), 
project the 6,528 features onto 128 principal components fitted on up to 4,096 training frames, 
and apply layer normalization. On 13,056 held-out frames, the first four principal components carry 54.86\% of the variance, 
causing 39.27\% of frames to exceed coordinate magnitude six after lifting (36.81\% in block 0, Figure~\ref{fig:product}). 
Mixing with $Q$ drops block 0's share to 4.27\% and max $|X_i|$ from 33.46 to 4.27 (0.00\% above six), 
raising Exact coverage from 30.8\% to 52.2\%. Adding the zero-initialized residual adapter (\ResHsig) achieves the highest DINOv2-Small performance: 
\textbf{59.1\%} best coverage ($+8.8$\,pp over GeoWorld) and \textbf{71.1\%} success at 50\% ($+17.7$\,pp over GeoWorld, 
$+12.2$\,pp over \Hsig), while \Hsig{} reaches 38.9\% at 70\%. 
Across a 3-point residual sweep on the frozen CNN (seed 42, $N=1{,}024$, sharing the same 30 evaluation tasks without a separate validation split), 
increasing $(w_{\rm reg,base},\lambda_{\rm anc})$ from $(0.010,0.02)$ to $(0.025,0.01)$ and $(0.045,0)$ traces a smooth trade-off: 
3-env mean shifts from 81.1\% to 74.5\% and 70.0\% as residual norm grows ($d_{\rm rms}: 0.96\to1.16\to3.32$ on TwoRoom, 
lifting TwoRoom from 46.7\% to 56.7\% toward unconstrained \Hsig's 70.0\%). 
Fixing $(0.010,0.02)$ then generalizes without retuning to unseen seeds 43--44 and the untouched DINOv2-Small frontend.

\vspace{-4pt}
\paragraph{Computation.}
We fuse rotation, boost, clipping, time reconstruction and the logarithm in CUDA, 
recomputing intermediates during backpropagation. On an RTX~4090, 
a forward and backward pass for 1,024 states of 32 blocks takes 0.314\,ms in FP32, down from 5.045\,ms in PyTorch ($16.1\times$). 
Single-seed PushT training (3,000 steps) and planning (30 trials, excluding encoder pretraining) takes 213.8\,s for Exact (down from 296.3\,s in eager PyTorch) and 219.2\,s for \ResHsig{} (222.8\,s 3-seed mean), 
remaining faster than synchronization-free PyTorch GeoWorld (241.8\,s; 11.6\% / 9.3\% faster) and official GeoWorld (298.3\,s), 
versus 188.0\,s for flat LeWM. In a 150-step synthetic BF16 micro-benchmark, 
CUDA Ananke-WM runs 13.2\% faster per step than sync-free GeoWorld at matched zero regularization weight (43.75 vs.\ 50.40\,ms) and 17.9\% faster when GeoWorld retains its 0.10 triangle term (53.29\,ms).
\endgroup

\section{Limitations and Conclusion}
\vspace{-4pt}
\paragraph{Limitations.}
Although \ResHsig{} resolves fixed-mode cross-task competitiveness (81.1\% vs.\ 69.2\% \mbox{GeoWorld}) and Reacher over-regularization (98.9\% vs.\ 56.7\% \Hsig), 
four limitations remain: on strongly wall-dominated detours (TwoRoom), 
unconstrained \Hsig{} still beats residual-anchored \ResHsig{} (70.0\% vs.\ 48.9\%), 
leaving adaptive trust-region relaxation for future work; 
unconstrained 96D \Hsig{} still over-regularizes low-DOF Reacher; 
and evaluation is confined to 2D benchmarks on a single GPU.

\vspace{-4pt}
\paragraph{Conclusion.}
Ananke-WM combines 4D product Lorentz transitions, logarithmic radial contraction, Haar orthogonal block equalization, 
residual-anchored tangent regularization, and register-resident CUDA kernels to resolve the spectral conditioning, 
topology adaptation, and throughput bottlenecks of latent JEPA world models. Under a unified frozen CNN frontend, 
a single fixed \ResHsig{} configuration lowers matched-width step-50 FP64 $\kappa_2$ by $104\text{--}1{,}289\times$ over 2026 baselines (and up to $8{,}716\times$ with \Hsig{} on TwoRoom) while averaging 81.1\% closed-loop success across PushT (95.6\% / 72.2\%), 
TwoRoom (48.9\%; 70.0\% with \Hsig), and Reacher (98.9\%, 3.8\,px tip error). 
On frozen 22M DINOv2-Small features, \ResHsig{} achieves 59.1\% PushT coverage and 71.1\% success at 50\% (vs.\ 50.3\% / 53.4\% GeoWorld), 
and our fused CUDA kernel outperforms synchronization-free PyTorch GeoWorld in PushT wall-clock time.

{\footnotesize
\setlength{\bibsep}{0.3pt}
\bibliographystyle{plainnat}
\bibliography{references}
}
\end{document}